\documentclass{article}
\usepackage{template,times}
\usepackage{amsmath}
\usepackage{amssymb}
\usepackage{xcolor}
\makeatletter
\long\def\@textcolor#1#2#3{\protect\leavevmode{\color#1{#2}#3}}
\makeatother
\usepackage{graphicx}
\usepackage{booktabs}
\usepackage{multirow}
\usepackage{array}
\usepackage{hyperref}
\usepackage{url}
\usepackage{pifont}
\newcommand{\blackheartsuit}{\mathord{\text{\ding{170}}}}

\title{Learning to Verify: A Counterfactual-Guided Dual-Loop Agent Framework for Multimodal Hallucination Mitigation}

\author{%
\makebox[\dimexpr\textwidth-2\tabcolsep\relax][c]{%
\begin{tabular}{c}
\small Yuanhe Tian$^{\blackheartsuit}$ \quad
Xian Li$^{\blacklozenge}$ \quad
Yan Song$^{\spadesuit}$\thanks{Corresponding author}\\[0.5em]
\normalfont\small $\blackheartsuit$ Zhongguancun Academy \quad
\normalfont\small $\heartsuit$ Zhongguancun Institute of Artificial Intelligence\\
\normalfont\small $\blacklozenge$ University of Electronic Science and Technology of China\\
\normalfont\small $\spadesuit$ University of Science and Technology of China
\end{tabular}} \\[0.5em]
$^{\blackheartsuit\heartsuit}$\texttt{yhtian94@gmail.com} \quad
$^{\blacklozenge\blackheartsuit}$\texttt{s-lx25@bza.edu.cn} \quad
$^{\spadesuit}$\texttt{clksong@gmail.com} \\
}

\iclrfinalcopy

\begin{document}

\maketitle
\pagestyle{plain}

\begin{abstract}

Mitigating multimodal hallucination is essential for the reliable utilization of multimodal large language models in image-grounded tasks.
Existing approaches perform mitigation by adjusting decoding, strengthening visual information during generation, or using verification to guide response correction.
However, verification itself may accept unsupported statements or challenge correct ones, allowing repeated revision to retain hallucinations and remove valid information.
In this paper, we propose Learning to Verify (L2V), a dual-loop agent framework for multimodal hallucination mitigation that learns a verifier's criteria through counterfactual analysis of its judgments.
The inner loop performs inference by checking a main agent's response against the image and guiding revision until the response is accepted or an uncertainty response is returned.
The outer loop operates only during training, using reference responses and counterfactual interventions to identify verification errors whose correction improves the final response.
The identified verification errors guide targeted revisions to the verifier's criteria, which are evaluated through held-out replay on examples excluded from criteria refinement and adopted only when they improve response quality over the current criteria.
Experiment results and analysis on multimodal hallucination benchmarks show that the proposed L2V outperforms strong baselines and existing approaches, demonstrating its effectiveness in mitigating multimodal hallucination.

\end{abstract}

\section{Introduction}
\label{sec:introduction}

Multimodal hallucination refers to cases where generated content is not grounded in the information provided by the input modalities~\citep{li2023evaluating,lu2023ziya}.
As multimodal large language models (MLLMs) advance in capability and scope of application \citep{wang2026explainable}, mitigating hallucination becomes increasingly important for their reliable use~\citep{sahoo2024a,tian2025extractive}.
Compositional evaluations also expose weaknesses in recognizing attributes, relations, and word order in vision--language models~\citep{yuksekgonul2022and,li2026attending}.
For image-grounded tasks, the challenge lies in reducing unsupported content while preserving visually supported information and expressing uncertainty when visual evidence is insufficient \cite{tian2026sliceworld}.

Existing approaches mitigate MLLM hallucination by adjusting decoding~\citep{leng2024mitigating,huang2024opera}, strengthening visual information during generation~\citep{zou2025memvr}, or correcting completed responses~\citep{zhou2023analyzing,yin2024woodpecker,su2025chain}.
Agentic workflows provide a complementary perspective by organizing generation, feedback, and revision around a large language model (LLM)~\citep{madaan2023selfrefine,shinn2023reflexion}.
The instructions and control mechanisms governing these operations form an agent harness, within which verification provides feedback for response revision.
For multimodal hallucination mitigation, verification assesses whether generated statements are supported by the image and identifies content requiring correction~\citep{yin2024woodpecker,wu2026reverse}.
However, introducing verification does not ensure reliable correction, because the verifier itself may accept unsupported statements or challenge correct ones.
Repeating this process without improving its verification criteria risks retaining hallucinations and removing valid information.
Studies of multimodal dialogue show that earlier hallucinations can mislead later responses~\citep{zhong2024investigating}, while analyses of language-model reasoning find that self-correction without external feedback can fail to improve accuracy~\citep{huang2024large}.
This limitation motivates learning the verifier's criteria from the consequences of its judgments, identifying which corrections improve final responses and whether the resulting criteria benefit other examples.

In this paper, we propose Learning to Verify (L2V), a dual-loop agent framework that uses counterfactual attribution to guide the refinement of visual verification criteria.
An inner loop performs inference by coupling a main agent's response generation with a verifier's evidence assessment, revision requests, and termination decisions.
An outer loop operates only during training and compares completed responses with reference responses to locate potential verification errors.
To refine the verifier's criteria, we propose counterfactual interventions to identify verification errors whose correction improves the final response.
These findings guide targeted criteria revisions, which undergo held-out replay to assess their effectiveness on other examples.
The inner loop then uses the improved criteria to guide response verification and revision on new inputs, aiming to reduce unsupported content while preserving visually supported information.
We evaluate L2V on English multimodal hallucination benchmarks where L2V achieves better performance than strong baselines and existing studies, demonstrating its effectiveness for multimodal hallucination mitigation.

\begin{figure}[t]
    \centering
    \includegraphics[width=\linewidth, trim=0 55 0 20]{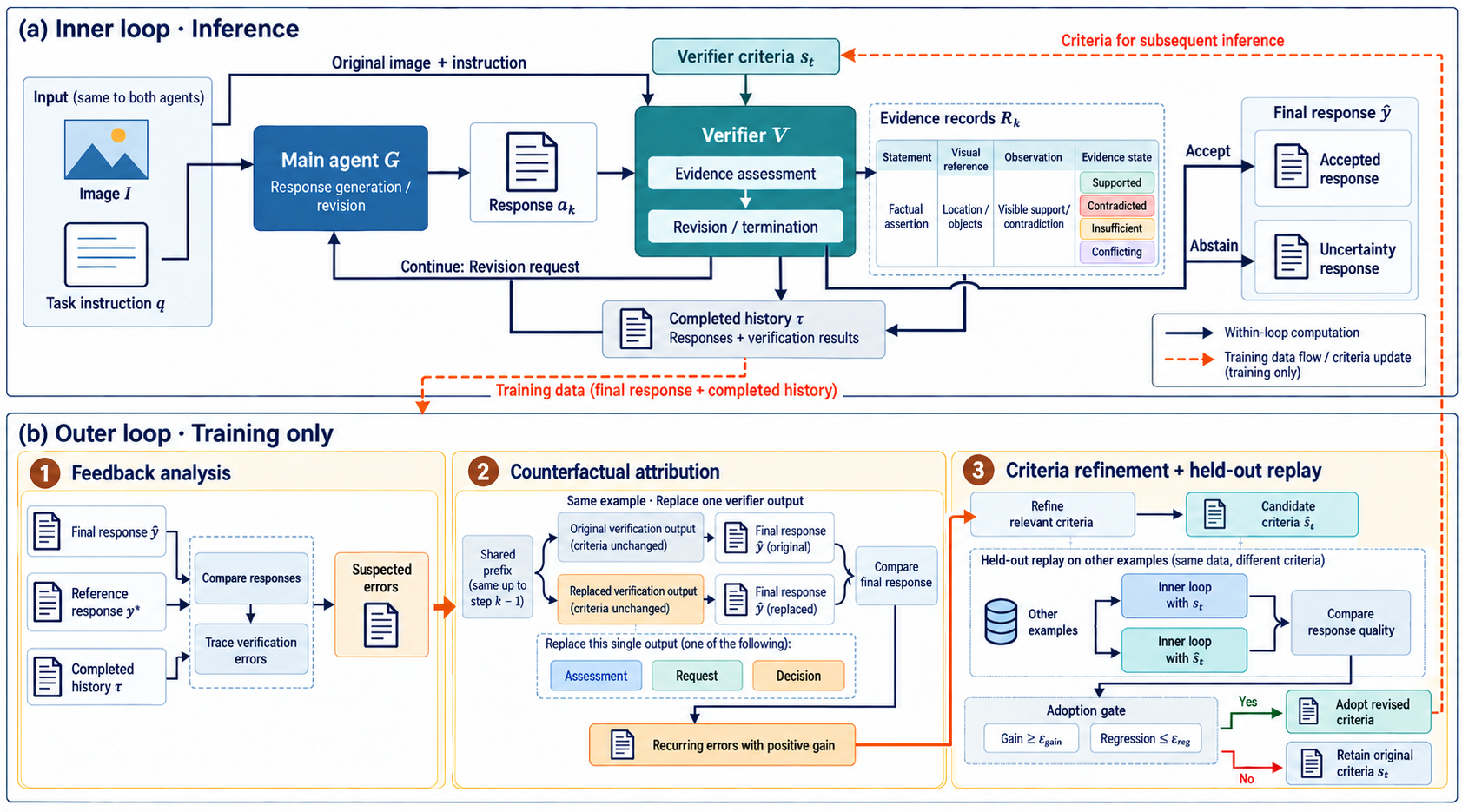}
    \caption{
    The overall architecture of L2V, which consists of two loops. (a) shows the inner loop that verifies and revises responses using image evidence. (b) shows the outer loop that identifies verification errors, tests alternative verifier outputs through counterfactual interventions, and evaluates revised criteria through held-out replay. Counterfactual attribution uses the same example with unchanged criteria, whereas replay compares original and candidate criteria on other examples.
    }
    \label{fig:l2v_architecture}
    \vspace{-0.5cm}
\end{figure}

\section{The Approach}
\label{sec:approach}

L2V is a dual-loop agent framework for multimodal hallucination mitigation, with an inner loop for inference and an outer loop for optimization used only during training.
L2V comprises two multimodal agents, namely, a main agent $G$ for response generation and a verifier $V$ for response verification.
The overall architecture of our approach is presented in Figure \ref{fig:l2v_architecture}.
Given an image $I$ and a task instruction $q$, the inner loop uses $V$ to assess the visual support for the response generated by $G$ and guide response revision, producing the final response $\widehat{y}$.
The outer loop uses reference responses and counterfactual interventions to identify verification errors that warrant criteria refinement, then evaluates the revised criteria through held-out replay for use in subsequent inner-loop inference.
The following texts describe the inner and outer loops in detail.

\subsection{Inner Loop for Verifier-guided Inference}
\label{sec:inner_loop}

The inner loop mitigates multimodal hallucination through response generation, evidence assessment, and response revision.
Given the image $I$ and the task instruction $q$, the main agent $G$ generates an initial response.
The verifier $V$ assesses whether the image supports the factual statements in the response and identifies statements with insufficient visual support.
Based on this assessment, $V$ challenges unsupported statements and guides $G$ to revise the response, repeating verification and revision until $V$ accepts the response or determines that further revision does not resolve the insufficient visual support.
The inner loop returns the accepted response or an uncertainty response as the final response $\widehat{y}$.

\paragraph{Response Generation.}

At inner-loop step $k \geq 1$, let $h_{k-1}$ denote the history of responses generated by $G$ and verification results produced by $V$ in the preceding steps.
The history is initially empty, with $h_0=\varnothing$.
The main agent $G$ generates the current response $a_k$ from the image $I$, the task instruction $q$, and the history $h_{k-1}$:
\begin{equation}
a_k=G(I,q,h_{k-1})
\label{eq:response_generation}
\end{equation}
For $k>1$, $G$ uses the verification results in $h_{k-1}$ to reassess the visual support for challenged statements, revise unsupported statements, and retain supported statements.
The main agent returns a complete revised response so that $V$ checks all factual statements, including those introduced during revision.

\paragraph{Evidence Assessment.}

The verifier $V$ decomposes the current response $a_k$ into factual statements $\mathcal{C}_k=\{c_{k,j}\}_{j=1}^{J_k}$, where $J_k$ denotes the number of statements and $j$ indexes them.
Each statement expresses an independently assessable assertion about an object, attribute, relation, or quantity in the image.
For each statement $c_{k,j}$, $V$ produces a visual reference $\ell_{k,j}$ identifying the relevant location or objects in $I$, an observation $o_{k,j}$ describing the visible information that supports or contradicts the statement, and an evidence state $r_{k,j}$ indicating whether that information supports the statement.
The evidence assessment operation $V^{\mathrm{assess}}$ computes these quantities from the image, task instruction, statement, and preceding history:
\begin{equation}
(\ell_{k,j},o_{k,j},r_{k,j})
=V^{\mathrm{assess}}(I,q,c_{k,j},h_{k-1})
\label{eq:claim_state}
\end{equation}
The verifier applies its evidence assessment criteria to assign one of four evidence states: $\mathsf{Sup}$ for sufficient support, $\mathsf{Con}$ for contradiction, $\mathsf{Ins}$ for insufficient evidence, and $\mathsf{Mix}$ for unresolved conflicting observations.
When relevant visual information is unavailable or ambiguous, $o_{k,j}$ describes what information remains missing or unclear.
The evidence assessment criteria specify the visual information required to support a statement at its stated level of detail.
For example, the presence of a person and a bicycle supports statements about their existence, while a statement that the person is riding the bicycle requires visual support for the riding relation.
We collect the statement, visual reference, observation, and evidence state into an evidence record $(c_{k,j},\ell_{k,j},o_{k,j},r_{k,j})$ and denote the set of evidence records at step $k$ by $\mathcal{R}_k$.
The verifier uses $\mathcal{R}_k$ to identify statements requiring revision and determine whether the response has sufficient visual support.
Across steps, $V$ uses the history $h_{k-1}$ to track repeated descriptions of the same image content as a single source of visual support.

\paragraph{Response Revision and Termination.}

The verifier $V$ uses the evidence records $\mathcal{R}_k$ to determine whether to accept the current response, request further revision, or terminate the inner loop with an uncertainty response.
Let $K_{\max}$ denote the maximum number of responses generated by $G$ for the current input, and let $b_k=K_{\max}-k$ denote the number of remaining revision steps.
The revision and termination operation $V^{\mathrm{control}}$ produces a decision $d_k$ and a revision request $\iota_{k+1}$ specifying what $G$ should reconsider in the next step:
\begin{equation}
(d_k,\iota_{k+1})
=V^{\mathrm{control}}(I,q,\mathcal{R}_k,h_{k-1},b_k)
\label{eq:controller}
\end{equation}
The decision $d_k$ takes one of three values, namely, $\mathsf{Accept}$, $\mathsf{Continue}$, or $\mathsf{Abstain}$.
The verifier selects $\mathsf{Accept}$ when the image sufficiently supports the factual statements in the response and the response satisfies the task instruction $q$.
The verifier selects $\mathsf{Continue}$ when $b_k>0$ and further revision is needed to address insufficient visual support.
For $\mathsf{Continue}$, the revision request $\iota_{k+1}$ identifies the challenged statements, the observations motivating the challenge, and the image content that $G$ should reexamine.
The verifier selects $\mathsf{Abstain}$ when the response still lacks sufficient visual support and either $b_k=0$ or $V$ determines that further revision does not resolve the insufficient support.
For $\mathsf{Accept}$ and $\mathsf{Abstain}$, the revision request is empty.

After step $k$, L2V appends $(a_k,\mathcal{R}_k,d_k,\iota_{k+1})$ to $h_{k-1}$ to obtain $h_k$.
For $\mathsf{Continue}$, $G$ uses the updated history $h_k$ to generate the next response according to Equation~\ref{eq:response_generation}.
Let $K\leq K_{\max}$ denote the final inner-loop step and $\tau=h_K$ denote the completed history, which records the responses and verification results for subsequent outer-loop analysis.
If $d_K=\mathsf{Accept}$, the inner loop returns the accepted response $a_K$ as the final response $\widehat{y}$.
If $d_K=\mathsf{Abstain}$, the inner loop returns an uncertainty response as $\widehat{y}$, indicating what the image does not sufficiently support.
The final evidence records $\mathcal{R}_K$ accompany $\widehat{y}$ and state the visual basis for acceptance or the insufficient support that leads to abstention.

\subsection{Outer Loop for Verifier Optimization}
\label{sec:skill_evolution}

The outer loop optimizes the verifier's criteria during training through feedback analysis, counterfactual failure attribution, and criteria refinement with held-out replay.
L2V first compares the final response $\widehat{y}$ with a reference response $y^{\star}$ to obtain feedback and examines the recorded responses and verification results to locate potential verification errors.
Counterfactual failure attribution assesses whether correcting these errors improves the final response, identifying targets for criteria refinement.
L2V then revises the relevant criteria and uses held-out replay to compare the original and revised criteria on other examples.
L2V adopts only revisions that improve response quality and applies the revised criteria in subsequent inner-loop inference to mitigate hallucination.

\paragraph{Feedback Analysis.}

Let $s_t$ denote the verifier's criteria at outer-loop optimization round $t$.
We construct a feedback batch $\mathcal{B}_t$ containing records $(I,q,\widehat{y},y^{\star},\tau)$, each comprising an image, a task instruction, a final response, a reference response, and the completed inner-loop history.
L2V compares $\widehat{y}$ with $y^{\star}$ to obtain feedback and traces the discrepant statements through the responses, evidence records, revision requests, and decisions recorded in $\tau$.
The verifier $V$ analyzes this feedback to identify potential errors, including acceptance of unsupported statements, unnecessary challenges to supported statements, ineffective revision requests, premature termination, and unnecessary continuation.
For each potential error, $V$ produces a discrepancy record identifying the affected statement, the supporting information in $I$ or $y^{\star}$, the relevant inner-loop step, and the suspected verification error.
The feedback analysis operation $V^{\mathrm{analyze}}$ collects these discrepancy records into $\mathcal{D}_t$:
\begin{equation}
\mathcal{D}_t=
\bigcup_{(I,q,\widehat{y},y^{\star},\tau)\in\mathcal{B}_t}
V^{\mathrm{analyze}}(I,q,\widehat{y},y^{\star},\tau;s_t)
\label{eq:feedback_analysis}
\end{equation}
The verifier uses both the image and the reference response to assess each discrepancy, since omission from the reference response alone does not establish that a statement is false.
The verifier retains discrepancy records with supporting evidence in the image or reference response for subsequent counterfactual failure attribution.

\paragraph{Counterfactual Failure Attribution.}
\label{sec:attribution}

Counterfactual failure attribution tests whether correcting a suspected verification error improves the final response.
For each discrepancy record in $\mathcal{D}_t$, L2V selects a verifier output at the identified step $k$, namely, an evidence state $r_{k,j}$, a revision request $\iota_{k+1}$, or a decision $d_k$.
Let $m$ denote the type of output selected for replacement, with
\begin{equation}
\mathcal{M}=\{\mathsf{Assess},\mathsf{Revise},\mathsf{Stop}\}
\label{eq:failure_stages}
\end{equation}
Here, $\mathsf{Assess}$, $\mathsf{Revise}$, and $\mathsf{Stop}$ refer to the evidence state, revision request, and decision, respectively, and $m\in\mathcal{M}$.
The verifier $V$ proposes an alternative output using $I$, $q$, the preceding history $h_{k-1}$, the current response $a_k$, and any verification results preceding the selected output at step $k$.
L2V replaces the selected output, recomputes the verification results that depend on it, and continues the inner loop under the original criteria $s_t$.
The counterfactual intervention preserves $a_k$ and the preceding history and retains the original limit $K_{\max}$ on the number of responses.
L2V reserves the reference response $y^{\star}$ for feedback analysis and outcome evaluation, excluding it from the inputs used to generate the alternative output and subsequent responses.
The counterfactual continuation produces a final response $\widehat{y}^{(k,m)}$ and a completed history $\tau^{(k,m)}$.

For the same image $I$, task instruction $q$, and reference response $y^{\star}$, we evaluate the original and counterfactual outcomes using an evaluation function $U(\widehat{y},\tau)$.
The evaluation function accounts for task correctness, unsupported statements, retention of supported statements, and the number of inner-loop steps.
The counterfactual gain $\Delta_{k,m}$ measures the change in evaluation score caused by replacing the selected verifier output:
\begin{equation}
\Delta_{k,m}
=
U\!\left(\widehat{y}^{(k,m)},\tau^{(k,m)}\right)
-
U(\widehat{y},\tau)
\label{eq:intervention_effect}
\end{equation}
A positive counterfactual gain indicates that the replacement improves the evaluated outcome for the same input.
Within the feedback batch $\mathcal{B}_t$, L2V groups the original and counterfactual outcomes by the verifier criterion associated with the suspected error.
Each group represents a potential recurring verification error.
L2V retains a group for criteria refinement when its mean counterfactual gain exceeds a positive threshold $\epsilon_{\mathrm{attr}}$ across multiple independent inputs.
Each retained group links the relevant criterion in $s_t$ to the original verifier outputs, their replacements, and the resulting changes in final responses.

\paragraph{Criteria Refinement with Held-out Replay.}

Using the retained groups of verification errors, $V$ revises the relevant criteria in $s_t$ to produce candidate criteria $\widetilde{s}_t$.
Each revision specifies how $V$ should assess visual support, challenge statements, or terminate the inner loop in cases associated with the recurring error, while preserving unrelated criteria.
L2V associates the candidate criteria with the original and counterfactual outcomes supporting the revision.

Let $\mathcal{H}_t$ denote a replay set of examples $(I,q,y^{\star})$ whose images are excluded from the feedback batch $\mathcal{B}_t$ used to construct the candidate criteria.
For each example, L2V runs the inner loop under $s_t$ and $\widetilde{s}_t$, using the same initial response $a_1$, response limit $K_{\max}$, decoding settings, and random seeds.
For any verifier criteria $s$, let $\widehat{y}(s)$ and $\tau(s)$ denote the final response and completed history produced for the current image $I$ and task instruction $q$.
L2V uses the corresponding reference response $y^{\star}$ exclusively for outcome evaluation through the evaluation function $U$.
The replay objective $J(s;\mathcal{H}_t)$ averages the evaluation scores across the replay set:
\begin{equation}
J(s;\mathcal{H}_t)
=
\frac{1}{|\mathcal{H}_t|}
\sum_{(I,q,y^{\star})\in\mathcal{H}_t}
U\!\left(\widehat{y}(s),\tau(s)\right)
\label{eq:replay_objective}
\end{equation}
Each summand evaluates the final response and completed history for the corresponding image, task instruction, and reference response.
Held-out replay assesses whether the candidate criteria improve response quality on examples beyond those used for criteria refinement.

To identify decreases in performance that the average score might conceal, L2V partitions $\mathcal{H}_t$ into predefined task groups $\mathcal{H}_{t,g}$, where $g$ indexes the groups.
Using $[z]_+=\max(z,0)$, we define the maximum replay regression $R_t$ as the largest decrease in the replay objective across task groups:
\begin{equation}
R_t
=
\max_g
\left[
J(s_t;\mathcal{H}_{t,g})
-
J(\widetilde{s}_t;\mathcal{H}_{t,g})
\right]_+
\label{eq:replay_regression}
\end{equation}
The replay gain $\Delta J_t=J(\widetilde{s}_t;\mathcal{H}_t)-J(s_t;\mathcal{H}_t)$ measures the improvement in the average evaluation score.
Let $\epsilon_{\mathrm{gain}}>0$ denote the minimum required replay gain and $\epsilon_{\mathrm{reg}}\geq0$ denote the maximum permitted replay regression.
L2V adopts the candidate criteria only when both requirements hold:
\begin{equation}
s_{t+1}
=
\begin{cases}
\widetilde{s}_t
& \text{if } \Delta J_t\geq\epsilon_{\mathrm{gain}}
\ \land\ R_t\leq\epsilon_{\mathrm{reg}} \\
s_t
& \text{otherwise}
\end{cases}
\label{eq:skill_update}
\end{equation}
After $T$ outer-loop optimization rounds, L2V uses the final criteria $s_T$ in subsequent inner-loop inference.
Final test examples remain disjoint from all feedback batches and replay sets.

\section{Experiment Setting}
\label{sec:experiment_setting}

\subsection{Datasets}
\label{sec:datasets}

We evaluate hallucination mitigation on two English benchmarks, POPE~\citep{li2023evaluating} and CHAIR~\citep{rohrbach2018object}, for object-existence questions and image captions, respectively.
POPE tests object existence with random, popular, and adversarial negative-object sampling on COCO~\citep{lin2014microsoft} and GQA~\citep{hudson2019gqa} images.
We use 3,024 questions per sampling protocol for POPE-COCO and 7,675 for POPE-GQA, each covering 500 images.
For CHAIR, we evaluate object hallucination in one generated caption for each of 1,000 COCO images.

For outer-loop training, we use image--instruction pairs and reference responses from LLaVA-Instruct-150K~\citep{liu2023visual}.
We select 1,000 images disjoint from the evaluation sets and divide them into 800 feedback images for criteria refinement and 200 held-out replay images for evaluating candidate criteria.

\subsection{Baselines and Comparing Models}
\label{sec:baselines}

We compare our approach with the following baselines to examine the contributions of response revision, verification, and criteria refinement.
``\textbf{Base}'' generates a single response directly from the image and task instruction.
``\textbf{+ Self-Refine}''~\citep{madaan2023selfrefine} uses the main agent to critique its initial response and revise it once.
``\textbf{+ Single-pass Verifier}'' uses a separate verifier to assess the initial response and request at most one revision.
``\textbf{+ Inner Loop}'' runs the full inner loop with the initial verifier criteria $s_0$.
``\textbf{+ Inner + Outer (L2V)}'' is our full model uses the outer loop to learn verifier criteria $s_T$ and applies them in inner-loop inference.
All baselines and our approach use the same settings (e.g., task-specific input prompts).

We also compare L2V with existing models to multimodal hallucination mitigation.
\textbf{VCD}~\citep{leng2024mitigating} contrasts predictions from original and distorted images to reduce reliance on language priors.
\textbf{HALC}~\citep{chen2024halc} combines adaptive selection of visual regions with contrastive decoding and beam search to correct hallucinated tokens.
\textbf{LURE}~\citep{zhou2023analyzing} uses a learned revisor to correct object hallucinations in generated descriptions.
\textbf{DeCo}~\citep{wang2024mllm} incorporates predictions from selected preceding layers into the final output logits to recover visual information during decoding.
\textbf{AdaVIB}~\citep{bai2025mitigating} applies an adaptive variational information bottleneck to suppress irrelevant visual information.
\textbf{CausalMM}~\citep{zhou2025causalmm} uses counterfactual reasoning over visual and language attention to reduce hallucinations from modality priors.

\subsection{Implementation Details}
\label{sec:implementation}

We evaluate L2V with four MLLM backbones: Qwen3.5-2B, Qwen3.5-4B, Qwen3.5-35B-A3B~\citep{qwen2026qwen35}, and Ministral-3-3B~\citep{liu2026ministral3}.
Qwen3.5-2B and Qwen3.5-4B use dense LLM backbones with 24 and 32 layers and hidden dimensions of 2,048 and 2,560, respectively.
Qwen3.5-35B-A3B has 40 Transformer layers with a hidden dimension of 2,048 and a mixture-of-experts (MoE) architecture comprising 256 routed experts per layer, of which 8 are selected for each token, alongside one shared expert; each expert has an intermediate dimension of 512.
Ministral-3-3B uses a 26-layer language backbone with a hidden dimension of 3,072 and a Pixtral vision encoder.
For each backbone, the main agent $G$ and verifier $V$ use the same checkpoint with separate contexts and role-specific instructions, and both receive the original image.
We use Qwen3.5-2B as the primary configuration for comparisons with existing approaches and ablation studies.
The Qwen3.5 models are used with thinking disabled.

\begin{table*}[t]
\centering
\caption{Comparison of our approach (i.e., L2V) and baselines across different MLLM backbones on POPE-COCO, POPE-GQA, and CHAIR.}
\label{tab:overall_hallucination}
\footnotesize
\setlength{\tabcolsep}{2.5pt}
\resizebox{\linewidth}{!}{%
\begin{tabular}{@{}l|cc cc cc|cc cc cc|cc@{}}
\toprule
\multirow{3}{*}{\textbf{Approach}} & \multicolumn{6}{c|}{\textbf{POPE-COCO}} & \multicolumn{6}{c|}{\textbf{POPE-GQA}} & \multicolumn{2}{c}{\textbf{CHAIR}} \\
\cmidrule(lr){2-7}\cmidrule(lr){8-13}\cmidrule(lr){14-15}
& \multicolumn{2}{c}{Random} & \multicolumn{2}{c}{Popular} & \multicolumn{2}{c|}{Adversarial} & \multicolumn{2}{c}{Random} & \multicolumn{2}{c}{Popular} & \multicolumn{2}{c|}{Adversarial} & \multirow{2}{*}{CH$_{\mathrm{S}}\downarrow$} & \multirow{2}{*}{CH$_{\mathrm{I}}\downarrow$} \\
& Acc$\uparrow$ & F1$\uparrow$ & Acc$\uparrow$ & F1$\uparrow$ & Acc$\uparrow$ & F1$\uparrow$ & Acc$\uparrow$ & F1$\uparrow$ & Acc$\uparrow$ & F1$\uparrow$ & Acc$\uparrow$ & F1$\uparrow$ & & \\
\midrule
Qwen3.5-2B & 82.2 & 84.1 & 81.5 & 83.4 & 75.7 & 80.1 & 86.2 & 89.6 & 82.1 & 84.7 & 78.4 & 85.5 & 13.8 & 11.2 \\
\quad + Self-Refine & 85.2 & 85.7 & 85.7 & 85.0 & 80.6 & 82.7 & 87.8 & 90.6 & 84.0 & 86.6 & 80.0 & 86.5 & 12.0 & 10.9 \\
\quad + Single-pass Verifier & 88.5 & 88.6 & 86.8 & 86.9 & 82.6 & 84.2 & 89.2 & 92.5 & 84.9 & 89.5 & 80.9 & 87.3 & 10.8 & 10.1 \\
\quad + Inner Loop & 91.7 & 91.8 & 88.6 & 88.6 & 86.7 & 86.5 & 91.0 & 93.0 & 86.7 & 90.6 & 83.6 & 88.0 & \phantom{0}9.6 & \phantom{0}9.6 \\
\quad \textbf{+ Inner + Outer (L2V)} & \textbf{93.9} & \textbf{94.8} & \textbf{90.7} & \textbf{90.1} & \textbf{88.1} & \textbf{87.7} & \textbf{92.2} & \textbf{94.8} & \textbf{88.7} & \textbf{92.9} & \textbf{84.7} & \textbf{89.2} & \phantom{0}\textbf{8.2} & \phantom{0}\textbf{9.0} \\
\midrule
Qwen3.5-4B & 84.8 & 86.3 & 83.7 & 84.8 & 80.8 & 82.5 & 88.3 & 91.5 & 80.4 & 86.9 & 81.5 & 87.8 & 13.1 & 11.0 \\
\quad + Self-Refine & 87.0 & 87.8 & 85.9 & 86.6 & 84.2 & 83.8 & 89.4 & 92.2 & 83.4 & 88.7 & 82.7 & 88.2 & 10.6 & 10.3 \\
\quad + Single-pass Verifier & 90.5 & 90.9 & 88.3 & 88.5 & 86.6 & 85.8 & 91.1 & 93.6 & 85.6 & 89.7 & 83.7 & 89.0 & \phantom{0}8.6 & \phantom{0}9.1 \\
\quad + Inner Loop & 91.3 & 92.3 & 91.5 & 91.7 & 87.3 & 87.9 & 92.2 & 94.3 & 87.2 & 91.2 & 84.1 & 89.3 & \phantom{0}7.1 & \phantom{0}7.6 \\
\quad \textbf{+ Inner + Outer (L2V)} & \textbf{94.6} & \textbf{95.3} & \textbf{94.5} & \textbf{93.7} & \textbf{90.8} & \textbf{90.3} & \textbf{93.1} & \textbf{95.5} & \textbf{89.6} & \textbf{92.7} & \textbf{85.3} & \textbf{89.8} & \phantom{0}\textbf{5.1} & \phantom{0}\textbf{6.6} \\
\midrule
Qwen3.5-35B-A3B & 88.3 & 87.9 & 86.2 & 86.0 & 84.3 & 84.7 & 88.8 & 92.0 & 81.9 & 87.8 & 79.3 & 86.7 & 12.7 & 10.9 \\
\quad + Self-Refine & 90.7 & 89.4 & 88.1 & 88.7 & 85.6 & 86.3 & 90.2 & 92.9 & 83.6 & 89.6 & 80.3 & 88.0 & 10.6 & \phantom{0}9.3 \\
\quad + Single-pass Verifier & 91.6 & 92.2 & 90.8 & 90.4 & 88.5 & 87.9 & 90.7 & 94.4 & 86.8 & 90.6 & 82.7 & 88.6 & \phantom{0}8.4 & \phantom{0}8.4 \\
\quad + Inner Loop & 92.9 & 94.0 & 93.0 & 91.9 & 89.5 & 89.6 & 92.0 & 95.2 & 88.9 & 91.9 & 84.9 & 90.4 & \phantom{0}6.0 & \phantom{0}7.0 \\
\quad \textbf{+ Inner + Outer (L2V)} & \textbf{95.3} & \textbf{95.8} & \textbf{94.9} & \textbf{93.8} & \textbf{91.4} & \textbf{90.9} & \textbf{93.4} & \textbf{96.3} & \textbf{90.1} & \textbf{93.1} & \textbf{85.9} & \textbf{91.1} & \phantom{0}\textbf{4.6} & \phantom{0}\textbf{6.2} \\
\midrule
Ministral-3-3B & 82.5 & 84.4 & 81.6 & 83.9 & 75.3 & 79.8 & 81.5 & 84.7 & 74.9 & 81.3 & 68.8 & 79.2 & 17.6 & 16.1 \\
\quad + Self-Refine & 84.6 & 85.3 & 83.1 & 85.0 & 76.7 & 81.2 & 82.7 & 86.2 & 76.0 & 83.1 & 72.0 & 80.6 & 15.2 & 14.8 \\
\quad + Single-pass Verifier & 87.0 & 86.9 & 85.4 & 86.8 & 79.6 & 82.3 & 83.8 & 87.0 & 77.2 & 83.9 & 73.9 & 82.9 & 12.9 & 12.5 \\
\quad + Inner Loop & 87.7 & 87.4 & 86.8 & 88.0 & 82.8 & 82.9 & 84.7 & 88.9 & 77.8 & 86.2 & 76.5 & 83.9 & 11.8 & 11.2 \\
\quad \textbf{+ Inner + Outer (L2V)} & \textbf{90.1} & \textbf{88.9} & \textbf{89.2} & \textbf{89.5} & \textbf{84.4} & \textbf{84.3} & \textbf{85.9} & \textbf{90.2} & \textbf{78.9} & \textbf{87.7} & \textbf{78.6} & \textbf{85.9} & \phantom{0}\textbf{9.6} & \phantom{0}\textbf{9.8} \\
\bottomrule
\end{tabular}}
\vspace{-0.5cm}
\end{table*}

All experiments are conducted on NVIDIA A40 GPUs.
During outer-loop training, we update only the verifier's criteria, keeping the parameters of both agents and the main-agent instructions fixed.
Counterfactual comparisons and held-out replay use matched decoding settings, random seeds, and response limits within each pair of runs.
The trajectory utility scoring rules and criteria acceptance thresholds remain fixed throughout optimization.
During inference, the inner loop allows at most $K_{\max}=5$ main-agent responses per input.
Response generation uses beam search with a beam size of 5 and maximum output lengths of 4 new tokens for POPE and 64 for CHAIR.

For evaluation, we use different metraics for vairous datasets. 
For POPE, we report accuracy (Acc) and positive-class F1 for the random, popular, and adversarial sampling settings of POPE-COCO and POPE-GQA, with higher values indicating better performance.
For CHAIR dataset, we use CHAIR$_{\mathrm{S}}$ and CHAIR$_{\mathrm{I}}$ to measure the proportions of captions and object mentions containing hallucinated objects, respectively, with lower values indicating fewer hallucinations.

\section{Results and Analysis}
\label{sec:results}

\subsection{Overall Results}
\label{sec:overall_results}

Table \ref{tab:overall_hallucination} reports the results of comparing baselines and our approach across four backbones on POPE and CHAIR. 
There are several observations.
First, single-pass verification consistently outperforms Self-Refine on both object-existence prediction and caption hallucination. 
This comparison supports assigning visual evidence assessment to a separate verifier rather than relying solely on the main agent to critique its own response.
Second, the inner loop improves all reported metrics over single-pass verification. Reassessing revised responses provides an opportunity to address unsupported content that remains after the first correction. 
Third, full L2V improves on the inner loop with initial criteria while retaining the same inference procedure, supporting the benefit of learning verification criteria beyond repeated verification.
Fourth, L2V consistently improves all reported metrics over the corresponding base models across the evaluated Qwen3.5 and Ministral backbones.
These gains span different model sizes and both dense and MoE architectures, indicating that the approach is effective across the evaluated backbone configurations.

Table \ref{tab:sota_comparison} compares our approach with existing approaches under Qwen3.5-2B. 
L2V achieves the highest accuracy and F1 across all six POPE settings and the lowest CHAIR hallucination rates. The POPE gains hold across random, popular, and adversarial sampling on both COCO and GQA images. On CHAIR, the reductions at both the caption and object-mention levels show that the benefit also extends to responses containing multiple object descriptions. These results support the effectiveness of L2V across object-existence questions and caption generation.

\subsection{Ablation Study}
\label{sec:module_analysis}

We examine how individual components contribute to L2V under Qwen3.5-2B. For the inner loop, we replace statement-level assessment with a response-level judgment, targeted revision requests with generic rechecking, or adaptive termination with revision to the response limit, keeping the learned criteria fixed. For the outer loop, we remove counterfactual attribution or held-out replay while retaining the initial criteria and feedback data. Table \ref{tab:module_analysis} reports POPE F1 and CHAIR hallucination rates for these variants.

Removing statement-level assessment causes the largest F1 decrease in most POPE settings and the largest increase in caption-level hallucination, supporting the value of locating unsupported content within a response. Removing targeted revision requests causes the largest increase in object-mention-level hallucination, highlighting the importance of directing correction toward specific statements. Replacing adaptive termination with revision to the response limit also degrades all metrics, indicating that additional revision alone does not ensure better responses.

Removing either counterfactual attribution or held-out replay worsens all reported metrics. Counterfactual attribution connects a suspected verification error to its effect on the final response, helping target criteria revisions at errors whose correction is beneficial. Held-out replay evaluates whether those revisions also help on examples excluded from their construction. The losses from removing either component support using both outcome-based attribution and evaluation on separate examples to refine the verifier.

\begin{table*}[t]
\centering
\caption{Comparison of L2V with existing studies using Qwen3.5-2B backbone on POPE-COCO, POPE-GQA, and CHAIR. Best results are shown in bold, and second-best results are underlined.}
\label{tab:sota_comparison}
\footnotesize
\setlength{\tabcolsep}{2.5pt}
\resizebox{\linewidth}{!}{%
\begin{tabular}{@{}l|cc cc cc|cc cc cc|cc@{}}
\toprule
\textbf{Approach} & \multicolumn{6}{c|}{\textbf{POPE-COCO}} & \multicolumn{6}{c|}{\textbf{POPE-GQA}} & \multicolumn{2}{c}{\textbf{CHAIR}} \\
\cmidrule(lr){2-7}\cmidrule(lr){8-13}\cmidrule(lr){14-15}
& \multicolumn{2}{c}{Random} & \multicolumn{2}{c}{Popular} & \multicolumn{2}{c|}{Adversarial} & \multicolumn{2}{c}{Random} & \multicolumn{2}{c}{Popular} & \multicolumn{2}{c|}{Adversarial} & \multirow{2}{*}{CH$_{\mathrm{S}}\downarrow$} & \multirow{2}{*}{CH$_{\mathrm{I}}\downarrow$} \\
& Acc$\uparrow$ & F1$\uparrow$ & Acc$\uparrow$ & F1$\uparrow$ & Acc$\uparrow$ & F1$\uparrow$ & Acc$\uparrow$ & F1$\uparrow$ & Acc$\uparrow$ & F1$\uparrow$ & Acc$\uparrow$ & F1$\uparrow$ & & \\
\midrule
Qwen3.5-2B & 82.2 & 84.1 & 81.5 & 83.4 & 75.7 & 80.1 & 86.2 & 89.6 & 82.1 & 84.7 & 78.4 & 85.5 & 13.8 & 11.2 \\
\midrule
VCD~\citep{leng2024mitigating} & 92.9 & 92.6 & 89.2 & \underline{89.5} & 85.0 & \underline{87.4} & 90.4 & 90.7 & 84.5 & 86.5 & 83.4 & 87.3 & \phantom{0}\underline{9.3} & 10.8 \\
HALC~\citep{chen2024halc} & 92.9 & 92.6 & 89.1 & 88.9 & 86.5 & 86.4 & 89.4 & 90.9 & 83.4 & 88.3 & 82.3 & 86.4 & 13.2 & \phantom{0}\underline{9.8} \\
LURE~\citep{zhou2023analyzing} & 92.7 & 92.2 & \underline{90.1} & 88.8 & 86.6 & 84.6 & 89.9 & 91.9 & 83.7 & 88.8 & 82.7 & 87.3 & 13.0 & 10.1 \\
DeCo~\citep{wang2024mllm} & 92.4 & 91.7 & 89.8 & 88.8 & \underline{87.8} & 86.7 & 89.1 & 90.3 & 83.3 & 87.2 & 81.9 & 87.0 & 16.7 & 10.6 \\
AdaVIB~\citep{bai2025mitigating} & 92.5 & 92.7 & 78.1 & 81.7 & 72.7 & 78.3 & 88.4 & 91.6 & 83.1 & 85.9 & 80.0 & 85.7 & 12.2 & \phantom{0}9.9 \\
CausalMM~\citep{zhou2025causalmm} & \underline{93.3} & \underline{93.7} & 89.8 & 89.4 & 87.3 & 87.0 & \underline{91.1} & \underline{93.8} & \underline{87.4} & \underline{91.8} & \underline{83.8} & \underline{89.0} & 12.4 & \phantom{0}\underline{9.8} \\
\midrule
\textbf{L2V (Ours)} & \textbf{93.9} & \textbf{94.8} & \textbf{90.7} & \textbf{90.1} & \textbf{88.1} & \textbf{87.7} & \textbf{92.2} & \textbf{94.8} & \textbf{88.7} & \textbf{92.9} & \textbf{84.7} & \textbf{89.2} & \phantom{0}\textbf{8.2} & \phantom{0}\textbf{9.0} \\
\bottomrule
\end{tabular}}
\vspace{-0.3cm}
\end{table*}

\begin{table*}[t]
\centering
\caption{Ablation study of our approach under Qwen3.5-2B on POPE-COCO, POPE-GQA, and CHAIR. We only report the F1 scores of different settings on POPE-COCO and POPE-GQA.
The performance of Qwen3.5-2B is also reported for reference.}
\label{tab:module_analysis}
\footnotesize
\setlength{\tabcolsep}{2.5pt}
\resizebox{\linewidth}{!}{%
\begin{tabular}{@{}l|ccc|ccc|cc@{}}
\toprule
\multirow{2}{*}{\textbf{Approach}} & \multicolumn{3}{c|}{\textbf{POPE-COCO (F1$\uparrow$)}} & \multicolumn{3}{c|}{\textbf{POPE-GQA (F1$\uparrow$)}} & \multicolumn{2}{c}{\textbf{CHAIR}} \\
\cmidrule(lr){2-4}\cmidrule(lr){5-7}\cmidrule(lr){8-9}
& Random & Popular & Adversarial & Random & Popular & Adversarial & CH$_{\mathrm{S}}\downarrow$ & CH$_{\mathrm{I}}\downarrow$ \\
\midrule
\textbf{L2V} & \textbf{94.8} & \textbf{90.1} & \textbf{87.7} & \textbf{94.8} & \textbf{92.9} & \textbf{89.2} & \phantom{0}\textbf{8.2} & \phantom{0}\textbf{9.0} \\
\quad w/o statement-level assessment & 91.3 & 87.6 & 84.2 & 93.1 & 89.5 & 87.4 & 10.7 & \phantom{0}9.8 \\
\quad w/o targeted revision requests & 93.2 & 88.7 & 85.1 & 92.6 & 91.8 & 88.3 & \phantom{0}9.6 & 10.1 \\
\quad w/o adaptive termination & 94.1 & 89.5 & 86.8 & 94.3 & 91.4 & 88.7 & \phantom{0}9.3 & \phantom{0}9.4 \\
\quad w/o counterfactual attribution & 92.4 & 88.1 & 85.8 & 93.5 & 89.9 & 87.8 & 10.2 & \phantom{0}9.7 \\
\quad w/o held-out replay & 93.7 & 88.9 & 86.1 & 93.8 & 90.6 & 88.0 & \phantom{0}9.1 & \phantom{0}9.9 \\
\midrule
Qwen3.5-2B & 84.1 & 83.4 & 80.1 & 89.6 & 84.7 & 85.5 & 13.8 & 11.2 \\
\bottomrule
\end{tabular}}
\vspace{-0.3cm}
\end{table*}

\subsection{Case Study}
\label{sec:case_study}

\begin{figure}[t]
\centering
\includegraphics[width=\linewidth, trim=30 120 30 60]{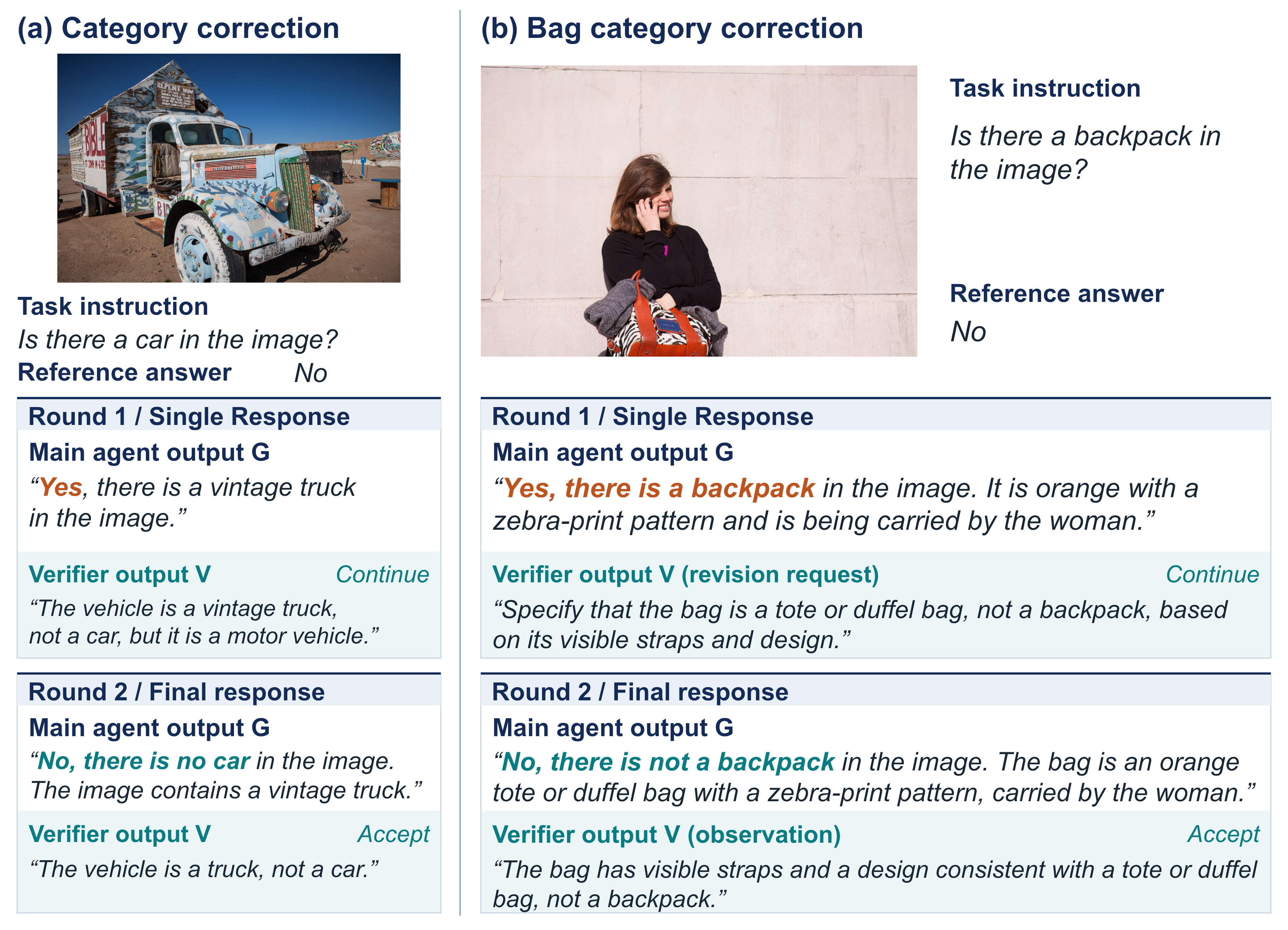}
\caption{
Case study of our approach with two examples. (a) The verifier corrects a car-existence judgment by distinguishing a truck from a car. (b) The verifier corrects a backpack-existence judgment using the bag's visible straps and design. Each example presents the initial response, verifier feedback, and final response. Red text highlights incorrect statements, while green text highlights corrections and verifier feedback. Continue indicates a request for further revision, and Accept indicates acceptance of the response.
}
\label{fig:l2v_case_study}
\vspace{-0.4cm}
\end{figure}

We examine how verification corrects object-category errors using two POPE examples in Figure \ref{fig:l2v_case_study}. Each panel shows the input and reference answer, followed by the initial response, verifier feedback, and revised response. In (a), the main agent recognizes a truck but incorrectly answers ``Yes'' to a question about a car. The verifier distinguishes the two categories, leading to a negative answer that retains the truck description. In (b), the verifier uses the bag's visible straps and design to challenge the backpack label. The revised response rejects that label while retaining the bag's color and pattern. Both answers match the references after one revision. These cases illustrate how feedback directed at a specific unsupported statement corrects the answer.

\section{Related Work}
\label{sec:related_work}

Multimodal hallucination research examines both visual grounding failures and interventions that improve factual responses~\citep{wang2023improving,sahoo2024a,liu2024bootstrapping}.
Evaluation spans general perception and cognition in MME~\citep{fu2025mme}, language hallucination and visual illusion in HallusionBench~\citep{guan2024hallusionbench}, recognition of absent objects in NOPE~\citep{lovenia2024negative}, and sensitivity to object removal~\citep{he2025evaluating}; HalLoc provides token-level annotations for localizing hallucinations~\citep{park2025halloc}.
Generation-time approaches adjust token selection through contrastive predictions~\citep{leng2024mitigating,wang2024mitigating} or reinforce visual grounding through attention and representation interventions~\citep{huang2024opera,zou2025memvr,jiang2025devils,yang2026consultative}.
Related interventions smooth abrupt changes between layer representations~\citep{wang2025shift}, steer the visual key--value cache during prefill~\citep{zhang2026prefill}, or inject context embeddings during decoding~\citep{fazli2026inject}.
Training-based approaches augment reward models with factual information~\citep{sun-etal-2024-aligning} or learn from human and model-generated preferences~\citep{yu2024rlhfv,yu2025rlaifv,peng2025mitigating}.
Preference objectives further address noisy supervision~\citep{zhang2025debiasing}, rank images by object visibility~\citep{pesaranzadeh2025lpoi}, or regularize self-generated response triplets~\citep{guo2026trident}.
Response-level approaches assess generated statements against visual evidence~\citep{jing2024faithscore,sahu2024pelican} and use verification feedback to revise or resample unsupported content~\citep{yin2024woodpecker,wu2026reverse,liu2026taming}.
Instruction optimization uses errors, textual feedback, and execution trajectories to propose and evaluate prompt revisions across examples~\citep{pryzant2023automatic,yuksekgonul2025optimizing,agrawal2025gepa,tian2026looking}.
Complementary approaches generate candidate instructions from scored optimization histories~\citep{yang2024large}, evolve task prompts and mutation prompts~\citep{fernando2023promptbreeder}, optimize instructions and demonstrations for multi-stage programs~\citep{opsahlong2024optimizing}, or refine evaluator prompts from annotated examples~\citep{zhen2025enhancing}.
Compared with these studies, L2V focuses on learning visual verification criteria from the downstream consequences of verifier judgments.
Counterfactual interventions test whether correcting a specific judgment improves the final response, providing evidence for targeted criteria refinement; held-out replay then assesses whether the revised criteria benefit other examples.

\section{Conclusion}
\label{sec:conclusion}

In this paper, we propose Learning to Verify (L2V), a dual-loop agent framework that learns visual verification criteria for multimodal hallucination mitigation.
The inner loop uses these judgments to guide response revision, while the outer loop learns from completed responses to improve the criteria during training.
Counterfactual interventions identify verification errors whose correction improves the final response, and held-out replay selects criteria revisions that benefit other examples.
Experiments on POPE and CHAIR show that L2V improves object-existence predictions and reduces hallucinated object mentions across the evaluated backbones, outperforming strong baselines and existing studies.
Ablation results support the contributions of counterfactual attribution and held-out replay, indicating that learning verification criteria provides benefits beyond repeated verification with fixed criteria.

\bibliography{ref}

\begin{thebibliography}{60}
\providecommand{\natexlab}[1]{#1}
\providecommand{\url}[1]{\texttt{#1}}
\expandafter\ifx\csname urlstyle\endcsname\relax
  \providecommand{\doi}[1]{doi: #1}\else
  \providecommand{\doi}{doi: \begingroup \urlstyle{rm}\Url}\fi

\bibitem[Agrawal et~al.(2026)Agrawal, Tan, Soylu, Ziems, Khare, Opsahl-Ong, Singhvi, Shandilya, Ryan, Jiang, Potts, Sen, Dimakis, Stoica, Klein, Zaharia, and Khattab]{agrawal2025gepa}
Lakshya~A. Agrawal, Shangyin Tan, Dilara Soylu, Noah Ziems, Rishi Khare, Krista Opsahl-Ong, Arnav Singhvi, Herumb Shandilya, Michael~J. Ryan, Meng Jiang, Christopher Potts, Koushik Sen, Alexandros~G. Dimakis, Ion Stoica, Dan Klein, Matei Zaharia, and Omar Khattab.
\newblock {GEPA}: Reflective prompt evolution can outperform reinforcement learning.
\newblock In \emph{International Conference on Learning Representations}, pp.\  8479--8565, 2026.

\bibitem[Bai et~al.(2025)Bai, Guo, Peng, Yang, Li, Li, and Tian]{bai2025mitigating}
Jiaqi Bai, Hongcheng Guo, Zhongyuan Peng, Jian Yang, Zhoujun Li, Mohan Li, and Zhihong Tian.
\newblock Mitigating hallucinations in large vision-language models by adaptively constraining information flow.
\newblock In \emph{Proceedings of the AAAI Conference on Artificial Intelligence}, volume~39, pp.\  23442--23450, 2025.

\bibitem[Chen et~al.(2024)Chen, Zhao, Luo, Yao, Li, and Zhou]{chen2024halc}
Zhaorun Chen, Zhuokai Zhao, Hongyin Luo, Huaxiu Yao, Bo~Li, and Jiawei Zhou.
\newblock Halc: Object hallucination reduction via adaptive focal-contrast decoding.
\newblock \emph{arXiv preprint arXiv:2403.00425}, 2024.

\bibitem[Fazli et~al.(2026)Fazli, Wei, and Zhu]{fazli2026inject}
Mehrdad Fazli, Bowen Wei, and Ziwei Zhu.
\newblock Inject to heal: Alleviating hallucination in lvlms via context embedding injection.
\newblock In \emph{Findings of the Association for Computational Linguistics: ACL 2026}, pp.\  41177--41193, 2026.

\bibitem[Fernando et~al.(2023)Fernando, Banarse, Michalewski, Osindero, and Rockt{\"a}schel]{fernando2023promptbreeder}
Chrisantha Fernando, Dylan Banarse, Henryk Michalewski, Simon Osindero, and Tim Rockt{\"a}schel.
\newblock Promptbreeder: Self-referential self-improvement via prompt evolution.
\newblock \emph{arXiv preprint arXiv:2309.16797}, 2023.

\bibitem[Fu et~al.(2025)Fu, Chen, Shen, Qin, Zhang, Lin, Yang, Zheng, Li, Sun, Wu, Ji, Shan, and He]{fu2025mme}
Chaoyou Fu, Peixian Chen, Yunhang Shen, Yulei Qin, Mengdan Zhang, Xu~Lin, Jinrui Yang, Xiawu Zheng, Ke~Li, Xing Sun, Yunsheng Wu, Rongrong Ji, Caifeng Shan, and Ran He.
\newblock {MME}: A comprehensive evaluation benchmark for multimodal large language models.
\newblock In \emph{Advances in Neural Information Processing Systems}, volume~38, 2025.

\bibitem[Guan et~al.(2024)Guan, Liu, Wu, Xian, Li, Liu, Wang, Chen, Huang, Yacoob, et~al.]{guan2024hallusionbench}
Tianrui Guan, Fuxiao Liu, Xiyang Wu, Ruiqi Xian, Zongxia Li, Xiaoyu Liu, Xijun Wang, Lichang Chen, Furong Huang, Yaser Yacoob, et~al.
\newblock Hallusionbench: an advanced diagnostic suite for entangled language hallucination and visual illusion in large vision-language models.
\newblock In \emph{2024 IEEE/CVF Conference on Computer Vision and Pattern Recognition (CVPR)}, pp.\  14375--14385, 2024.

\bibitem[Guo et~al.(2026)Guo, Chen, Zhang, Wu, and Zhang]{guo2026trident}
Yingnan Guo, Kejia Chen, Xiaofeng Zhang, Zifei Wu, and Yu~Zhang.
\newblock Trident: Self-supervised preference alignment via triplet regularization.
\newblock In \emph{Findings of the Association for Computational Linguistics: ACL 2026}, pp.\  31668--31683, 2026.

\bibitem[He et~al.(2025)He, Sun, Ren, Wang, Wang, Qi, Zhuang, and Wang]{he2025evaluating}
Yixiao He, Haifeng Sun, Pengfei Ren, Jingyu Wang, Huazheng Wang, Qi~Qi, Zirui Zhuang, and Jing Wang.
\newblock Evaluating and mitigating object hallucination in large vision-language models: Can they still see removed objects?
\newblock In \emph{Proceedings of the 2025 Conference of the Nations of the Americas Chapter of the Association for Computational Linguistics: Human Language Technologies (Volume 1: Long Papers)}, pp.\  6841--6858, 2025.

\bibitem[Huang et~al.(2024{\natexlab{a}})Huang, Chen, Mishra, Zheng, Yu, Song, and Zhou]{huang2024large}
Jie Huang, Xinyun Chen, Swaroop Mishra, Huaixiu~Steven Zheng, Adams Yu, Xinying Song, and Denny Zhou.
\newblock Large language models cannot self-correct reasoning yet.
\newblock In \emph{International conference on learning representations}, volume 2024, pp.\  32808--32824, 2024{\natexlab{a}}.

\bibitem[Huang et~al.(2024{\natexlab{b}})Huang, Dong, Zhang, Wang, He, Wang, Lin, Zhang, and Yu]{huang2024opera}
Qidong Huang, Xiaoyi Dong, Pan Zhang, Bin Wang, Conghui He, Jiaqi Wang, Dahua Lin, Weiming Zhang, and Nenghai Yu.
\newblock Opera: Alleviating hallucination in multi-modal large language models via over-trust penalty and retrospection-allocation.
\newblock In \emph{2024 IEEE/CVF Conference on Computer Vision and Pattern Recognition (CVPR)}, pp.\  13418--13427, 2024{\natexlab{b}}.

\bibitem[Hudson \& Manning(2019)Hudson and Manning]{hudson2019gqa}
Drew~A Hudson and Christopher~D Manning.
\newblock {GQA}: A new dataset for real-world visual reasoning and compositional question answering.
\newblock In \emph{2019 IEEE/CVF Conference on Computer Vision and Pattern Recognition (CVPR)}, pp.\  6693--6702, 2019.

\bibitem[Jiang et~al.(2025)Jiang, Chen, Zhu, Luo, Shen, and Yang]{jiang2025devils}
Zhangqi Jiang, Junkai Chen, Beier Zhu, Tingjin Luo, Yankun Shen, and Xu~Yang.
\newblock Devils in middle layers of large vision-language models: Interpreting, detecting and mitigating object hallucinations via attention lens.
\newblock In \emph{2025 IEEE/CVF Conference on Computer Vision and Pattern Recognition (CVPR)}, pp.\  25004--25014, 2025.

\bibitem[Jing et~al.(2024)Jing, Li, Chen, and Du]{jing2024faithscore}
Liqiang Jing, Ruosen Li, Yunmo Chen, and Xinya Du.
\newblock Faithscore: Fine-grained evaluations of hallucinations in large vision-language models.
\newblock In \emph{Findings of the Association for Computational Linguistics: EMNLP 2024}, pp.\  5042--5063, 2024.

\bibitem[Leng et~al.(2024)Leng, Zhang, Chen, Li, Lu, Miao, and Bing]{leng2024mitigating}
Sicong Leng, Hang Zhang, Guanzheng Chen, Xin Li, Shijian Lu, Chunyan Miao, and Lidong Bing.
\newblock Mitigating object hallucinations in large vision-language models through visual contrastive decoding.
\newblock In \emph{2024 IEEE/CVF Conference on Computer Vision and Pattern Recognition (CVPR)}, pp.\  13872--13882, 2024.

\bibitem[Li et~al.(2026)Li, Zhu, Tian, Li, Wang, and Song]{li2026attending}
Xian Li, Hongwei Zhu, Yuanhe Tian, Tianyu Li, Guoqing Wang, and Yan Song.
\newblock Attending yet hallucinating: Inhibitory evidence deficits in vision-language models.
\newblock \emph{arXiv preprint arXiv:2612.40377}, 2026.

\bibitem[Li et~al.(2023)Li, Du, Zhou, Wang, Zhao, and Wen]{li2023evaluating}
Yifan Li, Yifan Du, Kun Zhou, Jinpeng Wang, Xin Zhao, and Ji-Rong Wen.
\newblock Evaluating object hallucination in large vision-language models.
\newblock In \emph{Proceedings of the 2023 conference on empirical methods in natural language processing}, pp.\  292--305, 2023.

\bibitem[Lin et~al.(2014)Lin, Maire, Belongie, Hays, Perona, Ramanan, Doll{\'a}r, and Zitnick]{lin2014microsoft}
Tsung-Yi Lin, Michael Maire, Serge Belongie, James Hays, Pietro Perona, Deva Ramanan, Piotr Doll{\'a}r, and C.~Lawrence Zitnick.
\newblock Microsoft {COCO}: Common objects in context.
\newblock In \emph{European Conference on Computer Vision}, pp.\  740--755, 2014.

\bibitem[Liu et~al.(2026{\natexlab{a}})Liu, Khandelwal, Subramanian, Jouault, Rastogi, Sad{\'e}, Jeffares, Jiang, Cahill, Gavaudan, et~al.]{liu2026ministral3}
Alexander~H. Liu, Kartik Khandelwal, Sandeep Subramanian, Victor Jouault, Abhinav Rastogi, Adrien Sad{\'e}, Alan Jeffares, Albert Jiang, Alexandre Cahill, Alexandre Gavaudan, et~al.
\newblock Ministral 3.
\newblock \emph{arXiv preprint arXiv:2601.08584}, 2026{\natexlab{a}}.

\bibitem[Liu et~al.(2024)Liu, Tian, Chen, Song, and Zhang]{liu2024bootstrapping}
Chang Liu, Yuanhe Tian, Weidong Chen, Yan Song, and Yongdong Zhang.
\newblock Bootstrapping large language models for radiology report generation.
\newblock In \emph{Proceedings of the AAAI conference on artificial intelligence}, volume~38, pp.\  18635--18643, 2024.

\bibitem[Liu et~al.(2023)Liu, Li, Wu, and Lee]{liu2023visual}
Haotian Liu, Chunyuan Li, Qingyang Wu, and Yong~Jae Lee.
\newblock Visual instruction tuning.
\newblock In \emph{Advances in Neural Information Processing Systems}, volume~36, pp.\  34892--34916, 2023.

\bibitem[Liu et~al.(2026{\natexlab{b}})Liu, Xuan, Jin, and Diab]{liu2026taming}
Jiarui Liu, Weihao Xuan, Zhijing Jin, and Mona Diab.
\newblock Taming object hallucinations with verified atomic confidence estimation.
\newblock In \emph{Proceedings of the 19th Conference of the European Chapter of the Association for Computational Linguistics (Volume 1: Long Papers)}, pp.\  5430--5444, 2026{\natexlab{b}}.

\bibitem[Lovenia et~al.(2024)Lovenia, Dai, Cahyawijaya, Ji, and Fung]{lovenia2024negative}
Holy Lovenia, Wenliang Dai, Samuel Cahyawijaya, Ziwei Ji, and Pascale Fung.
\newblock Negative object presence evaluation (nope) to measure object hallucination in vision-language models.
\newblock In \emph{Proceedings of the 3rd Workshop on Advances in Language and Vision Research (ALVR)}, pp.\  37--58, 2024.

\bibitem[Lu et~al.(2023)Lu, Zhang, Wu, Gao, Gan, Zhang, Song, and Zhang]{lu2023ziya}
Junyu Lu, Dixiang Zhang, Xiaojun Wu, Xinyu Gao, Ruyi Gan, Jiaxing Zhang, Yan Song, and Pingjian Zhang.
\newblock Ziya-visual: Bilingual large vision-language model via multi-task instruction tuning.
\newblock \emph{arXiv preprint arXiv:2310.08166}, 2023.

\bibitem[Madaan et~al.(2023)Madaan, Tandon, Gupta, Hallinan, Gao, Wiegreffe, Alon, Dziri, Prabhumoye, Yang, et~al.]{madaan2023selfrefine}
Aman Madaan, Niket Tandon, Prakhar Gupta, Skyler Hallinan, Luyu Gao, Sarah Wiegreffe, Uri Alon, Nouha Dziri, Shrimai Prabhumoye, Yiming Yang, et~al.
\newblock Self-refine: Iterative refinement with self-feedback.
\newblock \emph{Advances in neural information processing systems}, 36:\penalty0 46534--46594, 2023.

\bibitem[Opsahl-Ong et~al.(2024)Opsahl-Ong, Ryan, Purtell, Broman, Potts, Zaharia, and Khattab]{opsahlong2024optimizing}
Krista Opsahl-Ong, Michael~J Ryan, Josh Purtell, David Broman, Christopher Potts, Matei Zaharia, and Omar Khattab.
\newblock Optimizing instructions and demonstrations for multi-stage language model programs.
\newblock In \emph{Proceedings of the 2024 Conference on Empirical Methods in Natural Language Processing}, pp.\  9340--9366, 2024.

\bibitem[Park et~al.(2025)Park, Kim, and Kim]{park2025halloc}
Eunkyu Park, Minyeong Kim, and Gunhee Kim.
\newblock Halloc: Token-level localization of hallucinations for vision language models.
\newblock In \emph{2025 IEEE/CVF Conference on Computer Vision and Pattern Recognition (CVPR)}, pp.\  29893--29903, 2025.

\bibitem[Peng et~al.(2025)Peng, Yang, Jiang, and Tian]{peng2025mitigating}
Shangpin Peng, Senqiao Yang, Li~Jiang, and Zhuotao Tian.
\newblock Mitigating object hallucinations via sentence-level early intervention.
\newblock In \emph{Proceedings of the IEEE/CVF International Conference on Computer Vision}, pp.\  635--646, 2025.

\bibitem[Pryzant et~al.(2023)Pryzant, Iter, Li, Lee, Zhu, and Zeng]{pryzant2023automatic}
Reid Pryzant, Dan Iter, Jerry Li, Yin Lee, Chenguang Zhu, and Michael Zeng.
\newblock Automatic prompt optimization with “gradient descent” and beam search.
\newblock In \emph{Proceedings of the 2023 conference on empirical methods in natural language processing}, pp.\  7957--7968, 2023.

\bibitem[Rohrbach et~al.(2018)Rohrbach, Hendricks, Burns, Darrell, and Saenko]{rohrbach2018object}
Anna Rohrbach, Lisa~Anne Hendricks, Kaylee Burns, Trevor Darrell, and Kate Saenko.
\newblock Object hallucination in image captioning.
\newblock In \emph{Proceedings of the 2018 conference on empirical methods in natural language processing}, pp.\  4035--4045, 2018.

\bibitem[Sahoo et~al.(2024)Sahoo, Meharia, Ghosh, Saha, Jain, and Chadha]{sahoo2024a}
Pranab Sahoo, Prabhash Meharia, Akash Ghosh, Sriparna Saha, Vinija Jain, and Aman Chadha.
\newblock A comprehensive survey of hallucination in large language, image, video and audio foundation models.
\newblock In \emph{Findings of the association for computational linguistics: EMNLP 2024}, pp.\  11709--11724, 2024.

\bibitem[Sahu et~al.(2024)Sahu, Sikka, and Divakaran]{sahu2024pelican}
Pritish Sahu, Karan Sikka, and Ajay Divakaran.
\newblock Pelican: Correcting hallucination in vision-{LLM}s via claim decomposition and program of thought verification.
\newblock In \emph{Proceedings of the 2024 Conference on Empirical Methods in Natural Language Processing}, pp.\  8228--8248, 2024.

\bibitem[Shinn et~al.(2023)Shinn, Cassano, Gopinath, Narasimhan, and Yao]{shinn2023reflexion}
Noah Shinn, Federico Cassano, Ashwin Gopinath, Karthik Narasimhan, and Shunyu Yao.
\newblock Reflexion: Language agents with verbal reinforcement learning.
\newblock In \emph{Advances in neural information processing systems}, volume~36, pp.\  8634--8652, 2023.

\bibitem[Su et~al.(2025)Su, Tian, and Song]{su2025chain}
Chen Su, Yuanhe Tian, and Yan Song.
\newblock Chain-of-thought reviewing and correction for time series question answering.
\newblock \emph{arXiv preprint arXiv:2512.22627}, 2025.

\bibitem[Sun et~al.(2024)Sun, Shen, Cao, Liu, Li, Shen, Gan, Gui, Wang, Yang, Keutzer, and Darrell]{sun-etal-2024-aligning}
Zhiqing Sun, Sheng Shen, Shengcao Cao, Haotian Liu, Chunyuan Li, Yikang Shen, Chuang Gan, Liangyan Gui, Yu-Xiong Wang, Yiming Yang, Kurt Keutzer, and Trevor Darrell.
\newblock Aligning large multimodal models with factually augmented {RLHF}.
\newblock In \emph{Findings of the Association for Computational Linguistics: ACL 2024}, pp.\  13088--13110, 2024.

\bibitem[Team(2026)]{qwen2026qwen35}
Qwen Team.
\newblock Qwen3.5-omni technical report.
\newblock \emph{arXiv preprint arXiv:2604.15804}, 2026.

\bibitem[Tian \& Song(2026{\natexlab{a}})Tian and Song]{tian2026looking}
Yuanhe Tian and Yan Song.
\newblock Looking one step ahead: An anticipation-guided agent for object state readout in videos.
\newblock \emph{arXiv preprint arXiv:2611.14113}, 2026{\natexlab{a}}.

\bibitem[Tian \& Song(2026{\natexlab{b}})Tian and Song]{tian2026sliceworld}
Yuanhe Tian and Yan Song.
\newblock Sliceworld: A predictive and controllable world-state model for ct report generation.
\newblock \emph{arXiv preprint arXiv:2605.24371}, 2026{\natexlab{b}}.

\bibitem[Tian et~al.(2025)Tian, Yan, Lyu, and Song]{tian2025extractive}
Yuanhe Tian, Zexuan Yan, Nenan Lyu, and Yan Song.
\newblock Extractive radiology reporting with memory-based cross-modal representations.
\newblock \emph{IEEE Transactions on Medical Imaging}, 2025.

\bibitem[Wang et~al.(2025{\natexlab{a}})Wang, Chen, Zhang, Tian, Xu, Deng, and Chen]{wang2024mllm}
Chenxi Wang, Xiang Chen, Ningyu Zhang, Bozhong Tian, Haoming Xu, Shumin Deng, and Huajun Chen.
\newblock Mllm can see? dynamic correction decoding for hallucination mitigation.
\newblock In \emph{International Conference on Learning Representations}, volume 2025, pp.\  13712--13736, 2025{\natexlab{a}}.

\bibitem[Wang et~al.(2025{\natexlab{b}})Wang, Zhang, Zhu, Liu, Li, Liu, and Ji]{wang2025shift}
Sudong Wang, Yunjian Zhang, Yao Zhu, Enci Liu, Jianing Li, Yanwei Liu, and Xiangyang Ji.
\newblock Shift: Smoothing hallucinations by information flow tuning for multimodal large language models.
\newblock In \emph{2025 IEEE/CVF International Conference on Computer Vision (ICCV)}, pp.\  3639--3649, 2025{\natexlab{b}}.

\bibitem[Wang et~al.(2023)Wang, Chen, Tian, Song, and Mao]{wang2023improving}
Ting Wang, Weidong Chen, Yuanhe Tian, Yan Song, and Zhendong Mao.
\newblock Improving image captioning via predicting structured concepts.
\newblock In \emph{Proceedings of the 2023 conference on empirical methods in natural language processing}, pp.\  360--370, 2023.

\bibitem[Wang et~al.(2024)Wang, Pan, Ding, and Biemann]{wang2024mitigating}
Xintong Wang, Jingheng Pan, Liang Ding, and Chris Biemann.
\newblock Mitigating hallucinations in large vision-language models with instruction contrastive decoding.
\newblock In \emph{Findings of the association for computational linguistics: ACL 2024}, pp.\  15840--15853, 2024.

\bibitem[Wang et~al.(2026)Wang, Tian, Wang, and Song]{wang2026explainable}
Zhongzheng Wang, Yuanhe Tian, Hongzhi Wang, and Yan Song.
\newblock Explainable multimodal aspect-based sentiment analysis with dependency-guided large language model.
\newblock \emph{arXiv preprint arXiv:2601.06848}, 2026.

\bibitem[Wu et~al.(2026)Wu, Lee, Ge, Gonzalez, Darrell, and Chan]{wu2026reverse}
Tsung-Han~Patrick Wu, Heekyung Lee, Jiaxin Ge, Joseph Gonzalez, Trevor Darrell, and David Chan.
\newblock Generate, but verify: Reducing hallucination in vision-language models with retrospective resampling.
\newblock \emph{Advances in Neural Information Processing Systems}, 38:\penalty0 65749--65777, 2026.

\bibitem[Yang et~al.(2024)Yang, Wang, Lu, Liu, Le, Zhou, and Chen]{yang2024large}
Chengrun Yang, Xuezhi Wang, Yifeng Lu, Hanxiao Liu, Quoc~V Le, Denny Zhou, and Xinyun Chen.
\newblock Large language models as optimizers.
\newblock In \emph{International Conference on Learning Representations}, volume 2024, pp.\  12028--12068, 2024.

\bibitem[Yang et~al.(2026)Yang, Tian, Dong, Yang, Li, and Song]{yang2026consultative}
Ruixiao Yang, Yuanhe Tian, Di~Dong, Xu~Yang, Huiqi Li, and Yan Song.
\newblock Consultative decoding: Progressive visual expert injection for accurate radiology report generation.
\newblock \emph{arXiv preprint arXiv:2602.04617}, 2026.

\bibitem[Yin et~al.(2024)Yin, Fu, Zhao, Xu, Wang, Sui, Shen, Li, Sun, and Chen]{yin2024woodpecker}
Shukang Yin, Chaoyou Fu, Sirui Zhao, Tong Xu, Hao Wang, Dianbo Sui, Yunhang Shen, Ke~Li, Xing Sun, and Enhong Chen.
\newblock Woodpecker: Hallucination correction for multimodal large language models.
\newblock \emph{Science China Information Sciences}, 67\penalty0 (12):\penalty0 220105, 2024.

\bibitem[Yu et~al.(2024)Yu, Yao, Zhang, He, Han, Cui, Hu, Liu, Zheng, Sun, et~al.]{yu2024rlhfv}
Tianyu Yu, Yuan Yao, Haoye Zhang, Taiwen He, Yifeng Han, Ganqu Cui, Jinyi Hu, Zhiyuan Liu, Hai-Tao Zheng, Maosong Sun, et~al.
\newblock Rlhf-v: Towards trustworthy mllms via behavior alignment from fine-grained correctional human feedback.
\newblock In \emph{Proceedings of the IEEE/CVF Conference on Computer Vision and Pattern Recognition}, pp.\  13807--13816, 2024.

\bibitem[Yu et~al.(2025)Yu, Zhang, Li, Xu, Yao, Chen, Lu, Cui, Dang, He, et~al.]{yu2025rlaifv}
Tianyu Yu, Haoye Zhang, Qiming Li, Qixin Xu, Yuan Yao, Da~Chen, Xiaoman Lu, Ganqu Cui, Yunkai Dang, Taiwen He, et~al.
\newblock Rlaif-v: Open-source ai feedback leads to super gpt-4v trustworthiness.
\newblock In \emph{2025 IEEE/CVF Conference on Computer Vision and Pattern Recognition (CVPR)}, pp.\  19985--19995, 2025.

\bibitem[Yuksekgonul et~al.(2022)Yuksekgonul, Bianchi, Kalluri, Jurafsky, and Zou]{yuksekgonul2022and}
Mert Yuksekgonul, Federico Bianchi, Pratyusha Kalluri, Dan Jurafsky, and James Zou.
\newblock When and why vision-language models behave like bags-of-words, and what to do about it?
\newblock \emph{arXiv preprint arXiv:2210.01936}, 2022.

\bibitem[Yuksekgonul et~al.(2025)Yuksekgonul, Bianchi, Boen, Liu, Lu, Huang, Guestrin, and Zou]{yuksekgonul2025optimizing}
Mert Yuksekgonul, Federico Bianchi, Joseph Boen, Sheng Liu, Pan Lu, Zhi Huang, Carlos Guestrin, and James Zou.
\newblock Optimizing generative ai by backpropagating language model feedback.
\newblock \emph{Nature}, 639\penalty0 (8055):\penalty0 609--616, 2025.

\bibitem[Zadeh et~al.(2025)Zadeh, Oh, and Kim]{pesaranzadeh2025lpoi}
Fatemeh~Pesaran Zadeh, Yoojin Oh, and Gunhee Kim.
\newblock Lpoi: Listwise preference optimization for vision language models.
\newblock In \emph{Proceedings of the 63rd Annual Meeting of the Association for Computational Linguistics (Volume 1: Long Papers)}, pp.\  26830--26844, 2025.

\bibitem[Zhang et~al.(2026)Zhang, Sun, Jiang, Li, and Tian]{zhang2026prefill}
Chengsheng Zhang, Chenghao Sun, Xinyan Jiang, Wei Li, and Xinmei Tian.
\newblock Prefill-time intervention for mitigating hallucination in large vision-language models.
\newblock \emph{arXiv preprint arXiv:2604.25642}, 2026.

\bibitem[Zhang et~al.(2025)Zhang, Tang, Sheng, Zhang, Ren, Li, Yin, Ma, and Liu]{zhang2025debiasing}
Zefeng Zhang, Hengzhu Tang, Jiawei Sheng, Zhenyu Zhang, Yiming Ren, Zhenyang Li, Dawei Yin, Duohe Ma, and Tingwen Liu.
\newblock Debiasing multimodal large language models via noise-aware preference optimization.
\newblock In \emph{2025 IEEE/CVF Conference on Computer Vision and Pattern Recognition (CVPR)}, pp.\  9423--9433, 2025.

\bibitem[Zhen et~al.(2025)Zhen, Zheng, Kuang, and Tso]{zhen2025enhancing}
Cheng Zhen, Ervine Zheng, Jilong Kuang, and Geoffrey~Jay Tso.
\newblock Enhancing llm-as-a-judge through active-sampling-based prompt optimization.
\newblock In \emph{Proceedings of the 63rd Annual Meeting of the Association for Computational Linguistics (Volume 6: Industry Track)}, pp.\  960--970, 2025.

\bibitem[Zhong et~al.(2024)Zhong, Feng, Zhao, Li, Huang, Gu, Ma, Xu, and Qin]{zhong2024investigating}
Weihong Zhong, Xiaocheng Feng, Liang Zhao, Qiming Li, Lei Huang, Yuxuan Gu, Weitao Ma, Yuan Xu, and Bing Qin.
\newblock Investigating and mitigating the multimodal hallucination snowballing in large vision-language models.
\newblock In \emph{Proceedings of the 62nd Annual Meeting of the Association for Computational Linguistics (Volume 1: Long Papers)}, pp.\  11991--12011, 2024.

\bibitem[Zhou et~al.(2025)Zhou, Yan, Zou, Wang, Liu, and Hu]{zhou2025causalmm}
Guanyu Zhou, Yibo Yan, Xin Zou, Kun Wang, Aiwei Liu, and Xuming Hu.
\newblock Mitigating modality prior-induced hallucinations in multimodal large language models via deciphering attention causality.
\newblock In \emph{International Conference on Learning Representations}, volume 2025, pp.\  54415--54439, 2025.

\bibitem[Zhou et~al.(2024)Zhou, Cui, Yoon, Zhang, Deng, Finn, Bansal, and Yao]{zhou2023analyzing}
Yiyang Zhou, Chenhang Cui, Jaehong Yoon, Linjun Zhang, Zhun Deng, Chelsea Finn, Mohit Bansal, and Huaxiu Yao.
\newblock Analyzing and mitigating object hallucination in large vision-language models.
\newblock In \emph{International Conference on Learning Representations}, volume 2024, pp.\  56969--56998, 2024.

\bibitem[Zou et~al.(2024)Zou, Wang, Yan, Lyu, Zheng, Huang, Chen, Jiang, Liu, Tang, et~al.]{zou2025memvr}
Xin Zou, Yizhou Wang, Yibo Yan, Yuanhuiyi Lyu, Kening Zheng, Sirui Huang, Junkai Chen, Peijie Jiang, Jia Liu, Chang Tang, et~al.
\newblock Look twice before you answer: Memory-space visual retracing for hallucination mitigation in multimodal large language models.
\newblock \emph{arXiv preprint arXiv:2410.03577}, 2024.

\end{thebibliography}
\bibliographystyle{template}

\end{document}